\documentclass[11pt]{article}
\usepackage[margin=0.80in]{geometry}
\usepackage{amsmath, amssymb}
\usepackage{graphicx}
\usepackage{booktabs}
\usepackage{natbib}
\usepackage[utf8]{inputenc}
\usepackage{booktabs}  
\usepackage{tabularx}  
\usepackage{graphicx}   
\usepackage{color}
\usepackage{hyperref}
\usepackage{tikz}
\usetikzlibrary{positioning, arrows.meta, shapes.geometric}

\usepackage{booktabs}
\usepackage{tabularx}
\usepackage{float}
\usepackage{graphicx}
\usepackage{multirow}
\title{A Modular Multiagent AI Explanation Framework and Causal Association Study for Risk Analysis of Alzheimer's Disease}
\author{Siyuan Chen, MPH, The University of Melbourne, Australia\\
Fahad Mostafa, PhD, Arizona State University, USA}
\date{}

\begin{document}

\maketitle

\begin{abstract}

\textbf{Importance:}
Alzheimer’s disease (AD) is the leading cause of dementia worldwide and represents a major public health challenge. Although machine learning (ML) models can achieve strong predictive performance, prediction alone does not distinguish clinical predictors from potentially modifiable factors. Clinical translation therefore requires transparent risk stratification, individualized explanation, and integration of complementary statistical, predictive, and causal-association analyses within an interpretable framework.

\textbf{Objective:}
To develop and validate ML models for AD classification, identify global and patient-specific determinants using explainable artificial intelligence (XAI), evaluate covariate-adjusted associations of lifestyle exposures using double machine learning (DML), and integrate these components within a modular multiagent analytical framework.

\textbf{Methods:}
This cross-sectional study analyzed a publicly available dataset of 2,149 individuals aged 60--90 years. The primary outcome was binary AD diagnosis. Model performance was evaluated using AUROC, AUPRC, sensitivity, specificity, precision, F1 score, and accuracy. Risk-factor analyses incorporated LASSO, Elastic Net, Random Forest, Gradient Boosting, and SHAP. Cross-fitted DML with Random Forest nuisance models evaluated lifestyle-related associations. The multiagent framework comprised coordinated analytical modules for data preprocessing, model development and evaluation, risk-factor identification, explainability, and causal-association assessment; these modules were predefined computational components rather than autonomous or large language model--based agents.

\textbf{Results:}
Gradient Boosting achieved the highest predictive performance (AUROC, 0.946; 95\% CI, 0.92--0.97; AUPRC, 0.938), while Random Forest demonstrated comparable discrimination (AUROC, 0.943; 95\% CI, 0.91--0.97) and the highest specificity (0.971). Functional Assessment, activities of daily living (ADL), MMSE, Memory Complaints, and Behavioral Problems consistently emerged as dominant predictors across ML and explainability analyses. SHAP demonstrated substantial patient-level heterogeneity despite stable global feature rankings. DML did not identify complementary evidence regarding associations between lifestyle exposures and AD-related outcomes. The coordinated multiagent framework integrated population-level prediction, individualized explanation, and lifestyle-association evidence while preserving the distinction between predictive importance and potential modifiability.

\textbf{Conclusions:}
The framework combines population-level predictive performance with patient-specific explanations and complementary lifestyle-association analyses, supporting development of reproducible and clinically interpretable decision-support approaches.\\

\end{abstract} 
\newpage

\section{Introduction}
Alzheimer’s disease (AD) is a chronic neurodegenerative disorder characterized by progressive cognitive decline, memory loss, and functional deterioration \cite{jicha2010conceptual, sohrabi2019cognitive, perluigi2024oxidative, kirova2015working}. With an aging global population, the public health burden is growing fast. In 2025, an estimated 7.2 million Americans aged 65 and older were living with AD \cite{alzheimers2025facts}. In the US alone, annual AD-related healthcare expenditures are projected to reach \$384 billion in 2025 \cite{alzheimers2025facts}. Therefore, early detection is essential for initiating therapeutic interventions, planning care, and improving patient outcomes \cite{safi2025identification}. 

AD usually starts with mild memory loss and difficulty in finishing daily tasks. Over time, people may face serious problems including language problems, disorientation, mood changes, and loss of self-care ability \cite{alatrany2024explainable}. Traditional diagnostic approaches rely heavily on clinical assessment, neuropsychological testing, and biomarkers such as amyloid-beta and tau proteins \cite{knopman2021alzheimer}. However, many standard methods remain invasive, expensive, or limited in predictive accuracy in the early stages. 

Machine learning (ML) offers a practical informatics response to this gap. By learning patterns from large, multimodal clinical datasets, ML models can support risk stratification and early case identification \cite{adlung2021machine, roy2026clinically}. Furthermore, these tools can identify potential high-risk groups by analyzing both clinical symptoms and genetic data, which may save time and resources \cite{jo2022deep, kim2022deep, lukhele2026development}. Although ML models have already proven accurate in predicting various diseases, the research gap on their transparency and interpretability remains \cite{mohamed2025alzheimer}. To be useful in clinical settings, clinicians need to know why a patient is diagnosed as high-risk, and which factors drive that decision at both population and individual level \cite{prosperi2020causal}. This is where medical informatics moves from prediction to decision support.

Moreover, AD risk is shaped by genetic, clinical, and environmental factors. Autosomal dominant mutations in the amyloid precursor protein (\textit{APP}), presenilin 1 (\textit{PSEN1}) and presenilin 2 (\textit{PSEN2}) genes, along with the apolipoprotein epsilon 4 (\textit{APOE4}), play a major role in some cases \cite{bekris2010genetics, cortini2018epileptic}. Beyond genetics, disease progression is also influenced by age, education, comorbid disease, and environmental toxins \cite{bhushan2018alzheimer, monteiro2023alzheimer}. According to the 2011 guidelines established by the National Institute on Aging and Alzheimer’s Association (NIA-AA), AD is commonly described across preclinical, mild cognitive impairment (MCI), and dementia stages \cite{tahami2022alzheimer}. Contemporary diagnosis includes MRI to assess atrophy and PET imaging to visualize protein deposition. Fluid biomarkers, including cerebrospinal fluid assays and newer plasma assays for p-tau and $A\beta$, can now identify Alzheimer's pathology before dementia and in some cases before symptoms appear \cite{frisoni2025new}. Access to these tests remains uneven, however, and in many settings diagnosis still depends on clinical assessment after functional decline has begun \cite{bari2021comparative}. 

Over the past decade, many research teams have dedicated significant effort to leveraging various ML models for the early identification of AD \cite{arya2023systematic}. ML uses different algorithms to identify underlying patterns in health data, making it generalized to broader populations \cite{rowe2021machine} \cite{sidey2019machine}. Alatrany et al.  \cite{alatrany2024explainable} proposed an explainable ML framework for the AD classification and longitudinal progression prediction. Their Support Vector Machine (SVM) model reported strong performance in both binary and multiclass tasks, and their framework also proved efficiency in long-term forecasting over a four-year period. Shaikh et al. \cite{shaikh2025deep} reviewed deep learning applications in AD and showed that multimodal fusion models consistently outperform unimodal baselines, with specific studies achieving diagnostic accuracies exceeding 95\% through the integration of MRI and PET. Kavitha et al. \cite{kavitha2022early} further showed that clinical features such as MMSE scores \cite{arevalo2021mini} and brain volume ratios (nWBV) \cite{kothai2025predicting} can support early-stage prediction from longitudinal MRI datasets. Bari Antor et al. \cite{bari2021comparative} compared several ML algorithms on smaller medical datasets and found that SVM often performed well, while Random Forest (RF) models could overfit in high-dimensional settings with limited sample size. Together, these studies show that ML can achieve strong discrimination in AD tasks. They also show that model choice, data type, and study design still vary widely across the literature. 

As ML for AD prediction has achieved strong accuracy, explainability has become the next major barrier to clinical use. Few studies examine whether explanations remain consistent across models, or whether the same predictors matter for different individual patients \cite{prosperi2020causal,samek2019explainable}. Shaikh et al. \cite{shaikh2025deep} and Mostafa et al.~\cite{mostafa2025deep} reviewed deep learning studies and reported growing use of XAI methods such as Grad-CAM, SHAP, and LIME, especially in imaging-based multimodal models. Alatrany et al. \cite{alatrany2024explainable} also paired high-performing classifiers with interpretable outputs for both cross-sectional classification and progression prediction. Local methods such as SHAP \cite{chen2023algorithms,roth1988introduction} can reveal patient-specific risk drivers, yet individual-level heterogeneity remains underreported. 
There is also an important distinction between explaining model output and identifying modifiable causal mechanisms. A feature may appear influential in an explanation while acting mainly as a confounder or downstream marker \cite{petinrin2026causal}. For this reason, explainability in AD should be assessed across methods and interpreted together with formal causal analysis.

Standard ML models are strong at association, but do not answer whether changing a factor would change the risk of outcome. Causal inference methods address this limitation by estimating effects while adjusting for confounding \cite{moore2012causal}. Petinrin et al. \cite{petinrin2026causal} employed Causal Forest models to distinguish authentic causal confounders from post-treatment variables, emphasizing that scientific questions in medicine often require explicit counterfactual reasoning, not only predictive accuracy. Zhang et al. \cite{zhang2024prioritizing} proposed a causal decision tree framework that replaces conventional correlation-based splits with causal discovery and significance testing, improving interpretability while maintaining classification performance. More recently, double machine learning (DML) \cite{chernozhukov2018double} has been used to combine flexible prediction with unbiased causal estimation. Jiang et al. \cite{jiang2025causal} has revealed the causal relationship between anti-dementia drug use and Medicare costs by employing DML. The approach has since been extended to other clinical domains and to binary outcomes on the odds scale, which makes it aplicable to diagnostic labels as well as continuous scores \cite{athisayamani2025novel,liu2021double}. By optimizing key risk factor combinations, You et al. \cite{you2022development} demonstrated ML-driven UKB-DRP model, which performed excellent in screening future dementia events within a healthy population. Yu et al.  \cite{yu2025investigating} suggested that neurological disorders have an immediate effect on dementia compared to other risk factors. These studies suggest that causal approaches can add value beyond prediction. In AD, however, lifestyle-related exposures are still often treated as ordinary input features rather than formal causal targets.

A separate line of work asks how these analyses should be organized rather than which single method performs best. Agentic systems built on large language models (LLMs) decompose a task into cooperating components that plan, retrieve, reason and act, and that design has been proposed as a route to clinical workflow automation and multiagent aided diagnosis \cite{qiu2024llm}. Recent work of Huang et al. \cite{huang2025adam} built ADAM-1, in which a computational agent, a summarisation agent and a classification agent work together with retrieval augmented generation to classify AD from paired clinical and microbiome data, and reported a higher mean F1 score and lower variance than an XGBoost baseline in a small cohort. Li et al. \cite{li2025care} developed CARE-AD, which assigns agents to primary care, neurology, psychiatry, geriatrics and psychology roles and forecasts AD from longitudinal electronic health record (EHR) notes up to ten years before the first diagnostic code. Shen et al. \cite{shen2026dementia} employed a coordinator agent to aggregate probabilistic outputs for syndrome level staging and phenotyping. Across  all these systems, dividing tasks into specific domains enhances interpretability for clinicians to inspect. Also, Zhu et al. \cite{zhu2026medagentboard} found that agent collaboration helped mainly with clinical workflow automation, while specialised conventional methods remained an advantage for structured EHR prediction. This finding shaped our own design. We therefore use agents to coordinate, explain and audit strong conventional classifiers rather than to replace them, and our agents are analytical modules within a fixed pipeline rather than language model agents.

Building upon the earlier sections, the existing dementia agent systems operate on unstructured notes, imaging or clinical data, and coordinate diagnostic reasoning \cite{huang2025adam, li2025care,shen2026dementia}. None of them assigns an agent to causal estimation, nor tests whether a predictor identified is generalizable. To our knowledge, no previous study has combined risk prediction, multi method explainability, causal estimation and consensus based integration within a single AD pipeline. For clinical informatics this matters, because modular design improves reproducibility, makes each analytical step easier to audit, and helps translate complex workflow into decision support that clinicians can reason about \cite{angelov2021explainable,li2026agentic}. 

In this study, we develop and evaluate an explainable ML-based multiagent system as an intervention for AD risk stratification. The intervention extends conventional risk prediction by integrating prediction, individualized interpretation, and evidence on modifiable exposures into a structured decision-support process. We first develop and validate supervised ML classifiers for binary AD diagnosis across multiple algorithms and performance metrics. Then, we apply explainable AI methods to identify both global predictors and patient-specific risk profiles. Next, we use DML to estimate causal associations of composite and component lifestyle exposures on AD-related outcomes while adjusting for baseline covariates. Collectively, we implement a lightweight multiagent intervention to integrate data processing, model evaluation, risk factor analysis, and interpretability assessment, and to examine consensus across analytical modules.

\section{Methods and Materials}
{This retrospective study used a publicly available cross-sectional AD cohort of 2,149 adults aged 60 to 90 years \cite{kharoua_2024}. Patient identifiers and administrative variables were excluded to prevent information leakage, and analyses were restricted to demographic, lifestyle, clinical, cognitive, functional, and behavioral features. The diagnosis of AD followed the binary diagnostic label provided in the dataset. Our primary objective was to identify and predict features contributing to AD using ML techniques on this cohort, and to interpret these predictions through explainable AI, DML for lifestyle-related association, and a multiagent framework for coordinated analysis. Figure~\ref{fig:multiagent_framework} depicts the entire workflow, detailing the techniques used for handling the dataset and the modeling process.} The complete analytical workflow is summarized in Algorithm-1 in Appendix. 

\subsection{Data Preprocessing and Statistical Analysis on Study Population}
The dataset contains comprehensive health information for 2,149 individuals, each uniquely identified by a patient identifier. Variables encompass multiple domains relevant to AD, including demographic characteristics, lifestyle factors, medical history, clinical measurements, cognitive assessments, functional assessments, behavioral symptoms, and diagnostic status. The dataset includes measures such as age, sex, ethnicity, education level, body mass index, smoking status, alcohol consumption, physical activity, diet quality, sleep quality, cardiovascular and metabolic comorbidities, blood pressure, lipid biomarkers, Mini-Mental State Examination (MMSE) scores \cite{cockrell2002mini}, functional assessment scores, activities of daily living (ADL) \cite{edemekong2019activities}, memory complaints, behavioral problems, and AD diagnosis. 
Since there is no missing information, we considered all 2,149 participants for this study. The primary outcome was a binary diagnosis of AD. 

\subsection{Machine Learning Model Development and Validation}

A supervised ML framework was developed to classify AD status using demographic, clinical, cognitive, behavioral, and metabolic variables. The outcome variable was binary AD diagnosis, and all analyses were conducted using standardized preprocessing and cross-validated model evaluation procedures. The dataset was randomly partitioned into training, validation, and test subsets using stratified sampling to preserve class balance. Specifically, 60\% of observations were allocated to the training set, 20\% to the validation set, and 20\% to the independent test set. Model training and hyperparameter evaluation were performed exclusively on the training and validation subsets, whereas the final test set was reserved for independent performance assessment. The dataset contained no missing values in any of the 2,149 records. Imputation steps were retained in the preprocessing pipeline for portability to external datasets but inactive in the present analysis. Eight ML classifiers were evaluated: Logistic Regression \cite{bisong2019logistic, divya2021genetic}, Support Vector Machine (SVM) \cite{pisner2020support}, Decision Tree \cite{ying2015decision}, Random Forest \cite{cutler2012random}, Gaussian Naive Bayes \cite{anand2022gaussian}, K-Nearest Neighbors (KNN) \cite{zhang2016introduction}, Multilayer Perceptron (MLP) neural network \cite{taud2017multilayer}, and Gradient Boosting Machines (GBM) \cite{aziz2020study,
natekin2013gradient}. Model performance was evaluated using multiple complementary classification metrics, including the F1 score, area under the receiver operating characteristic curve (AUROC), Matthews correlation coefficient (MCC), area under the precision--recall curve (AUPRC), and overall classification accuracy. These metrics were computed separately for the training, validation, and independent test sets. In addition, internal model stability and generalizability were assessed using 5-fold stratified cross-validation performed on the training dataset. Mean cross-validation performance and standard deviations were reported for all evaluation metrics. 

\begin{table}[htp!]
\centering
\caption{Candidate hyperparameter settings evaluated for ML models used in AD classification}
\label{tab:hyperparameters}
\small
\begin{tabular}{ll}
\toprule
\textbf{Model} & \textbf{Hyperparameter Choices Evaluated} \\
\midrule
Logistic Regression &
\texttt{solver = \{liblinear, lbfgs, saga\}}, \\
& \texttt{max\_iter = \{1000, 3000, 5000\}} \\

SVM &
\texttt{kernel = \{linear, rbf, poly\}}, \\
& \texttt{C = \{0.1, 1, 10\}} \\

Decision Tree &
\texttt{max\_depth = \{3, 5, 10, None\}}, \\
& \texttt{min\_samples\_split = \{2, 5, 10\}} \\

Random Forest &
\texttt{n\_estimators = \{100, 300, 500\}}, \\
& \texttt{max\_depth = \{5, 10, None\}} \\

Gaussian Naive Bayes &
\texttt{var\_smoothing = \{1e-9, 1e-8, 1e-7\}} \\

KNN &
\texttt{n\_neighbors = \{3, 5, 7, 9\}}, \\
& \texttt{weights = \{uniform, distance\}} \\

MLP Neural Network &
\texttt{hidden\_layer\_sizes = \{(32,), (64,32), (128,64)\}}, \\
& \texttt{activation = \{relu, tanh\}} \\

Gradient Boosting &
\texttt{n\_estimators = \{100, 200, 300\}}, \\
& \texttt{learning\_rate = \{0.01, 0.05, 0.1\}} \\
\bottomrule
\end{tabular}
\end{table}
To ensure transparency and reproducibility, the ML models were developed using prespecified hyperparameter settings rather than extensive automated tuning (see Table~\ref{tab:hyperparameters}). All models were trained within a unified preprocessing pipeline that handled missing data, standardized continuous predictors, and one-hot encoded categorical variables. Logistic regression was fit using the LIBLINEAR solver with an increased maximum iteration limit to promote convergence. The support vector machine used a radial basis function kernel with probability estimation enabled for downstream performance assessment. The Random Forest model was specified with 500 trees to improve stability, whereas the K-nearest neighbors classifier used seven neighbors based on a balance between bias and variance. The multilayer perceptron employed a two-hidden-layer architecture with 64 and 32 neurons, respectively, and an extended iteration limit to support convergence. Decision tree, Gaussian Naive Bayes, and gradient boosting models were fit with standard settings, with random seeds fixed where applicable to ensure reproducibility. These settings were applied consistently across the training, validation, test, and cross-validation procedures.

Moreover, to determine the extent to which model discrimination depended on variables closely related to clinically manifest AD, we conducted a prespecified diagnostic-leakage sensitivity analysis. MMSE, Functional Assessment, ADL, Memory Complaints, and Behavioral Problems were excluded from the predictor set. Models were retrained using only demographic, lifestyle, medical-history, cardiovascular, and metabolic variables. The original training, validation, and held-out test partitions were retained to ensure direct comparability with the primary analysis. All preprocessing operations, including standardization and categorical encoding, were estimated within the training partitions to prevent information leakage. Performance of the full and leakage-resistant models was compared using AUROC, AUPRC, sensitivity, specificity, accuracy, F1 score, Brier score, and calibration slope and intercept.

\subsection{Explainable Artificial Intelligence Analysis}

To enhance model interpretability and identify both global and individual-level determinants of AD risk, explainable artificial intelligence (XAI) techniques were applied to the best-performing Random Forest classifier. Global model explainability was assessed using Random Forest feature importance scores, which quantified the relative contribution of each predictor to overall model performance. Local model explainability was evaluated using SHAP(SHapley Additive exPlanations) analysis ~\cite{roth1988introduction, chen2023algorithms}, a game-theoretic framework that estimates the contribution of each feature to an individual prediction. SHAP values were computed for representative patients to identify patient-specific risk and protective factors influencing model output. Positive SHAP values indicated an increase in the predicted probability of AD, whereas negative SHAP values indicated a reduction in predicted risk. Global and local explainability analyses were integrated to characterize both population-level risk factors and inter-individual heterogeneity in disease prediction. The resulting explanations were compared with conventional statistical analyses and ML feature-importance rankings to assess consistency and robustness of the identified predictors.
To improve model interpretability, feature-importance analyses were conducted using multiple approaches, including LASSO logistic regression coefficients~\cite{li2022applying, ranstam2018lasso}, Random Forest variable importance~\cite{nicodemus2011stability}, Gradient Boosting importance measures~\cite{natekin2013gradient}, and SHAP. Moreover, correlation analyses and multicollinearity assessments were additionally performed to evaluate dependence structures among predictors and support interpretation of model-derived feature rankings.

\subsection{Double Machine Learning for Causal Association}
To evaluate the association of a composite healthy lifestyle on AD diagnosis and related outcomes, we applied the DML framework proposed by Chernozhukov et al. \cite{chernozhukov2018double}. In this cross-sectional cohort (N = 2,149), sleep quality, diet quality, and physical activity were each dichotomized at the sample median and summed into a lifestyle score (0–3). The primary exposure was a healthy lifestyle, defined as a score $\geq 2$. Secondary analyses examined each lifestyle component separately and dose patterns based on the lifestyle score. Outcomes were binary AD and memory complaints, and continuous MMSE and Functional Assessment scores.

We adjusted for 13 baseline covariates: age, sex, ethnicity, education, smoking, diabetes, hypertension, family history of AD, body mass index, alcohol consumption, cardiovascular disease, depression, and head injury. Covariate balance between treatment groups was assessed using absolute standardized mean differences, with values $> 0.1$ considered meaningful imbalance.

Covariate-adjusted associations were estimated with cross-fitted DML, using random-forest nuisance models and 5-fold sample splitting \cite{chernozhukov2018double, pedregosa2011scikit}. Continuous outcomes used the partially linear model. Let $\tilde y = Y-\hat E[Y\mid X]$
and $\tilde t = T-\hat E[T\mid X]$ be the cross-fitted residuals for the outcome and
the exposure, and let
\begin{equation}
\theta = \sum_{i=1}^{n}\tilde y_i\tilde t_i \Big/ \sum_{i=1}^{n}\tilde t_i^{2}
\end{equation}
be the target association. Its influence-function contribution is
$\psi_i=(\tilde y_i-\theta\tilde t_i)\tilde t_i$, and the standard error is
\begin{equation}
\mathrm{SE}(\theta)=\sqrt{\overline{\psi^{2}}}\,\big/\,\big(\sqrt{n}\,\overline{\tilde t^{2}}\big),
\end{equation}
where $n$ is the sample size and an overbar denotes a sample mean \cite{bang2005doubly}.
Binary outcomes used a cross-fitted, doubly robust augmented inverse-probability-weighted
estimator Confidence intervals
used the normal approximation. Benjamini--Hochberg adjustment was applied across
prespecified exposure--outcome contrasts \cite{benjamini1995controlling}.

\subsection{Multiagent Explainable Machine Learning Framework}
\begin{figure*}[htp!]
\centering
\includegraphics[width=\textwidth]{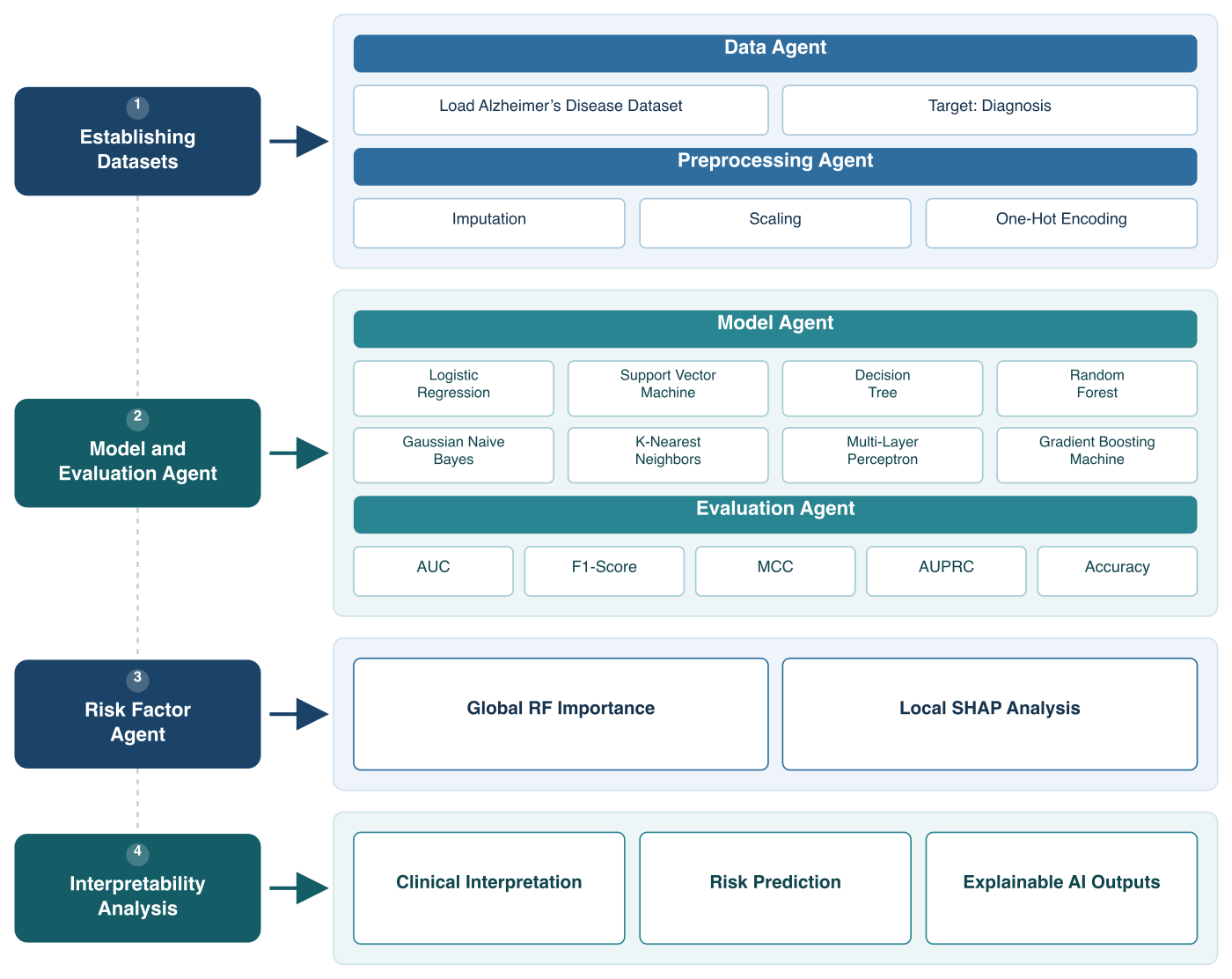}
\caption{
Overview of the proposed multiagent explainable artificial intelligence framework for AD risk prediction and interpretation. The workflow consists of four coordinated analytical layers. 
}
\label{fig:multiagent_framework}
\end{figure*}
In this part, a lightweight multiagent ML framework was developed to improve modularity, interpretability, and reproducibility of the AD prediction pipeline motivated by some recent works~\cite{samek2019explainable} \cite{biran2017explanation} \cite{angelov2021explainable}. 
The framework consisted of four coordinated analytical components: a Data Agent, a Model and Evaluation Agent, a Risk Factor Agent, and an Interpretability Analysis Agent (Figure~\ref{fig:multiagent_framework}).
The Data Agent handled dataset loading, feature grouping, and target definition, while the Preprocessing Agent performed missing-data imputation, standardization of continuous variables, and categorical feature encoding within a unified pipeline. A dedicated Model Agent implemented the Random Forest classifier, and the Evaluation Agent quantified predictive performance using discrimination and classification metrics. To enhance interpretability, a Risk Factor Agent was incorporated to identify both global and local predictors of AD. Global feature importance was derived using Random Forest importance measures, whereas patient-specific explanations were generated using SHAP. This approach enabled simultaneous identification of population-level risk factors and individualized prediction drivers. The multiagent architecture improved analytical transparency by separating data engineering, prediction, and explainability tasks into independent yet coordinated components, thereby supporting reproducible and clinically interpretable ML analyses.

Moreover, the proposed framework was implemented as a 'modular multiagent analytical system', in which each agent represents a predefined computational module responsible for a specific analytical task rather than an autonomous or large language model (LLM)-based agent. The framework includes coordinated modules for data preprocessing, machine learning model development and evaluation, risk-factor identification, explainability analysis, and causal-association assessment. Information is passed sequentially between modules within a fixed and reproducible analytical workflow. Thus, the term 'multiagent' refers to task-specific analytical components that coordinate complementary statistical and machine learning procedures, rather than autonomous agents that independently reason, plan, or make clinical decisions.

\section{Results}

\begin{figure}[htbp]
\centering
\includegraphics[width=0.95\linewidth]{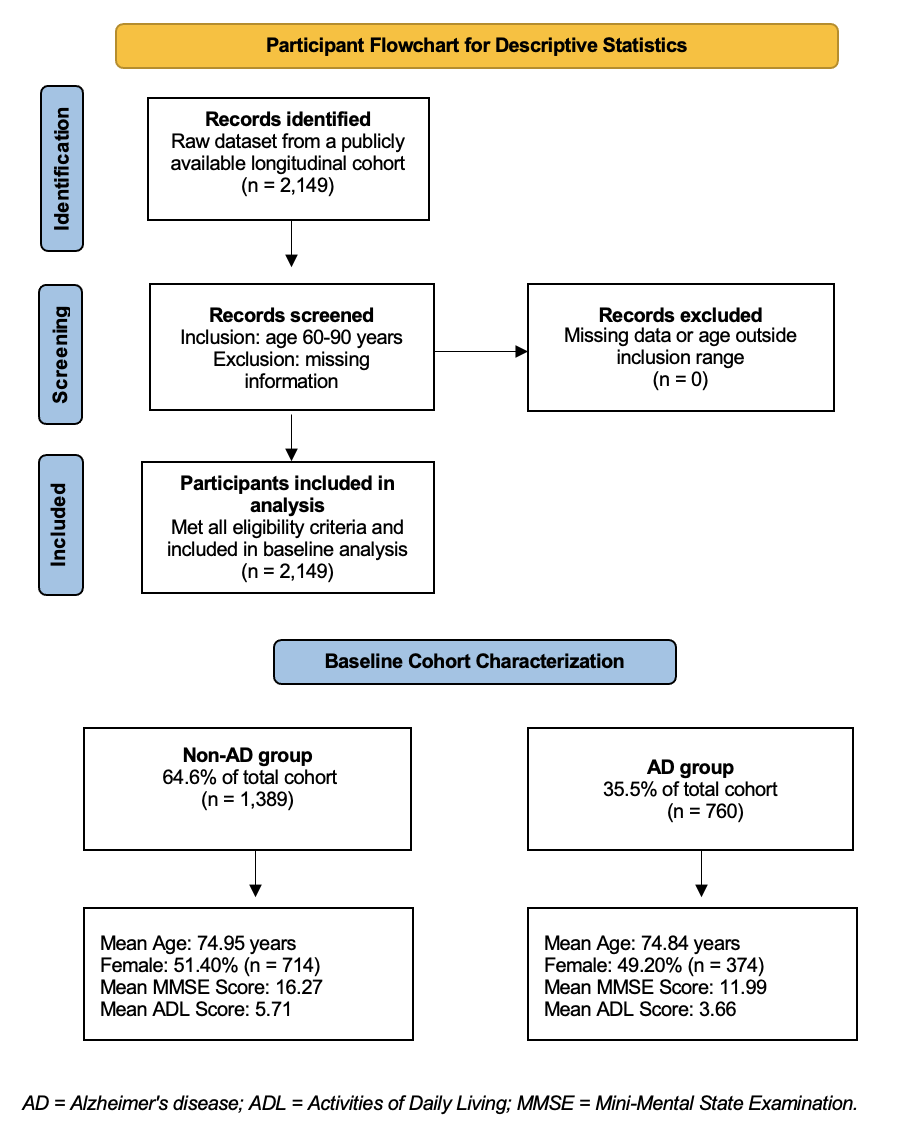}
\caption{Participant PRISMA flowchart and baseline cohort characterization. A total of 2,149 participants aged 60--90 years were identified from the publicly available AD dataset.}
\label{fig:participant_flow}
\end{figure}


Figure~\ref{fig:participant_flow} summarizes participant selection and baseline cohort characteristics. A total of 2,149 participants were identified from the publicly available AD dataset and screened for eligibility. All individuals met the predefined inclusion criteria of age 60--90 years and had complete information available for analysis; therefore, no records were excluded. The final analytical cohort consisted of 1,389 participants without AD (64.6\%) and 760 participants with AD (35.4\%).

The mean age was similar between the non-AD and AD groups (74.95 vs 74.84 years). The proportion of female participants was also comparable between groups (51.4\% vs 49.2\%). In contrast, substantial differences were observed in cognitive and functional measures. Participants with AD demonstrated markedly lower MMSE scores (11.99 vs 16.27) and lower ADL scores (3.66 vs 5.71) compared with individuals without AD. 
Table~\ref{tab:ad_full_summary} summarizes the associations between demographic, clinical, cognitive, behavioral, and laboratory variables and AD diagnosis. Among the continuous variables, the strongest differences between the AD and non-AD groups were observed for cognitive and functional measures. Patients with AD had substantially lower MMSE scores, Functional Assessment scores, and ADL scores compared with non-AD individuals. Sleep quality was also slightly lower in the AD group, whereas cholesterol HDL levels were marginally higher. In contrast, demographic and metabolic variables, including age, BMI, alcohol consumption, physical activity, blood pressure, and most lipid measures, showed relatively similar distributions between the two groups. For categorical variables, memory complaints and behavioral problems demonstrated the strongest associations with AD diagnosis. Individuals reporting memory complaints had markedly higher odds and relative risk of AD compared with those without memory complaints. Similarly, behavioral problems were substantially more common among AD patients and were associated with elevated odds of disease. Hypertension and cardiovascular disease showed modest increases in risk estimates, although their associations were weaker relative to the cognitive and behavioral variables. Other demographic and comorbidity-related variables, including sex, smoking, diabetes, depression, head injury, confusion, disorientation, personality changes, and forgetfulness, demonstrated comparatively limited differences between AD and non-AD groups.

\begin{table}[htp!]
\centering
\caption{Baseline demographic, clinical, cognitive, behavioral, and metabolic characteristics stratified by AD status, with corresponding odds ratios (ORs) and relative risks (RRs) for AD diagnosis. Cognitive and functional measures demonstrated the strongest associations with AD, whereas most demographic and metabolic variables showed comparatively weaker associations.}
\label{tab:ad_full_summary}
\small
\begin{tabularx}{\textwidth}{@{}Xcccc@{}}
\toprule
\textbf{Variables} & \textbf{non-AD} & \textbf{AD} & \textbf{OR (95\% CI)} & \textbf{RR (95\% CI)} \\
\midrule

\textit{Continuous (Mean $\pm$ SD)} & & & & \\

Age (years) & 74.95 $\pm$ 8.90 & 74.84 $\pm$ 9.15 & 1.00 (0.99--1.01) & 1.00 (0.99--1.01) \\

BMI (kg/m$^2$) & 27.52 $\pm$ 7.17 & 27.91 $\pm$ 7.30 & 1.01 (1.00--1.02) & 1.00 (1.00--1.01) \\

Alcohol Consumption & 10.07 $\pm$ 5.75 & 9.98 $\pm$ 5.77 & 1.00 (0.98--1.01) & 1.00 (0.99--1.01) \\

Physical Activity & 4.91 $\pm$ 2.87 & 4.94 $\pm$ 2.84 & 1.00 (0.97--1.04) & 1.00 (0.98--1.02) \\

Diet Quality & 4.97 $\pm$ 2.91 & 5.03 $\pm$ 2.91 & 1.01 (0.98--1.04) & 1.00 (0.98--1.02) \\

Sleep Quality & 7.12 $\pm$ 1.76 & 6.92 $\pm$ 1.76 & 0.94 (0.89--0.98) & 0.96 (0.93--0.99) \\

Systolic BP & 134.56 $\pm$ 25.95 & 133.72 $\pm$ 25.96 & 1.00 (1.00--1.00) & 1.00 (1.00--1.00) \\

Diastolic BP & 89.78 $\pm$ 17.67 & 89.97 $\pm$ 17.46 & 1.00 (1.00--1.01) & 1.00 (1.00--1.00) \\

Cholesterol Total & 225.00 $\pm$ 42.20 & 225.57 $\pm$ 43.19 & 1.00 (1.00--1.00) & 1.00 (1.00--1.00) \\

Cholesterol LDL & 125.36 $\pm$ 43.42 & 122.46 $\pm$ 43.23 & 1.00 (1.00--1.00) & 1.00 (1.00--1.00) \\

Cholesterol HDL & 58.73 $\pm$ 23.06 & 60.80 $\pm$ 23.24 & 1.00 (1.00--1.01) & 1.00 (1.00--1.00) \\

Cholesterol Trigly & 226.57 $\pm$ 101.91 & 231.41 $\pm$ 102.12 & 1.00 (1.00--1.00) & 1.00 (1.00--1.00) \\

MMSE Score & 16.27 $\pm$ 8.93 & 11.99 $\pm$ 7.23 & 0.94 (0.93--0.95) & 0.96 (0.96--0.97) \\

Functional Assessment & 5.86 $\pm$ 2.76 & 3.65 $\pm$ 2.57 & 0.75 (0.72--0.77) & 0.84 (0.82--0.85) \\

ADL Score & 5.71 $\pm$ 2.83 & 3.66 $\pm$ 2.70 & 0.78 (0.75--0.80) & 0.85 (0.84--0.87) \\

\addlinespace
\textit{Categorical (N, \%)} & & & & \\

Gender & & & & \\
\quad Male & 675 (48.6\%) & 386 (50.8\%) & 1.00 (ref) & 1.00 (ref) \\
\quad Female & 714 (51.4\%) & 374 (49.2\%) & 0.92 (0.77--1.09) & 0.94 (0.84--1.06) \\

Age group & & & & \\
\quad $<65$ & 210 (15.1\%) & 130 (17.1\%) & 1.00 (ref) & 1.00 (ref) \\
\quad 65--74 & 477 (34.3\%) & 241 (31.7\%) & 0.82 (0.62--1.07) & 0.88 (0.74--1.04) \\
\quad $\geq 75$ & 702 (50.5\%) & 389 (51.2\%) & 0.90 (0.70--1.15) & 0.93 (0.80--1.09) \\

Education Level & & & & \\
\quad Low & 824 (59.3\%) & 476 (62.6\%) & 1.00 (ref) & 1.00 (ref) \\
\quad High & 565 (40.7\%) & 284 (37.4\%) & 0.87 (0.73--1.04) & 0.91 (0.81--1.03) \\

Ethnicity & & & & \\
\quad Caucasian & 815 (58.7\%) & 463 (60.9\%) & 1.00 (ref) & 1.00 (ref) \\
\quad African American & 308 (22.2\%) & 146 (19.2\%) & 0.83 (0.66--1.05) & 0.89 (0.76--1.03) \\
\quad Asian & 122 (8.8\%) & 84 (11.1\%) & 1.21 (0.90--1.64) & 1.13 (0.94--1.35) \\
\quad Other & 144 (10.4\%) & 67 (8.8\%) & 0.82 (0.60--1.12) & 0.88 (0.71--1.08) \\

Smoking & 403 (29.0\%) & 217 (28.6\%) & 0.98 (0.80--1.19) & 0.99 (0.87--1.12) \\

Family History & 365 (26.3\%) & 177 (23.3\%) & 0.85 (0.69--1.05) & 0.90 (0.78--1.03) \\

Cardiovascular Disease & 189 (13.6\%) & 121 (15.9\%) & 1.20 (0.94--1.54) & 1.12 (0.96--1.31) \\

Diabetes & 221 (15.9\%) & 103 (13.6\%) & 0.83 (0.64--1.07) & 0.88 (0.74--1.05) \\

Depression & 281 (20.2\%) & 150 (19.7\%) & 0.97 (0.78--1.21) & 0.98 (0.85--1.13) \\

Head Injury & 135 (9.7\%) & 64 (8.4\%) & 0.85 (0.63--1.17) & 0.90 (0.73--1.11) \\

Hypertension & 194 (14.0\%) & 126 (16.6\%) & 1.22 (0.96--1.56) & 1.14 (0.98--1.32) \\

Memory Complaints & 161 (11.6\%) & 286 (37.6\%) & 4.60 (3.69--5.74) & 2.30 (2.07--2.55) \\

Behavioral Problems & 134 (9.6\%) & 203 (26.7\%) & 3.41 (2.69--4.34) & 1.96 (1.75--2.19) \\

Confusion & 293 (21.1\%) & 148 (19.5\%) & 0.90 (0.73--1.13) & 0.94 (0.81--1.08) \\

Disorientation & 229 (16.5\%) & 111 (14.6\%) & 0.87 (0.68--1.11) & 0.91 (0.77--1.07) \\

Personality Changes & 217 (15.6\%) & 107 (14.1\%) & 0.88 (0.69--1.14) & 0.92 (0.78--1.09) \\

Difficulty Tasks & 217 (15.6\%) & 124 (16.3\%) & 1.05 (0.83--1.34) & 1.03 (0.89--1.21) \\

Forgetfulness & 419 (30.2\%) & 229 (30.1\%) & 1.00 (0.82--1.21) & 1.00 (0.88--1.13) \\

\bottomrule
\end{tabularx}
\end{table}


Table~\ref{tab:detailed_model_performance} summarizes the predictive performance of eight ML algorithms for AD classification across 5-fold cross-validation and an independent test cohort. Overall, ensemble-based approaches consistently outperformed linear, distance-based, and probabilistic classifiers across all evaluation metrics. Gradient Boosting Machines achieved the best overall performance, obtaining the highest test AUROC (94.64\%), AUPRC (93.78\%), F1-score (93.38\%), Matthews correlation coefficient (89.80\%), and accuracy (95.35\%). Random Forest demonstrated similarly strong performance, achieving the highest cross-validation AUROC (95.19\%) and excellent test-set performance across all metrics, including an AUROC of 94.26\%, AUPRC of 92.67\%, F1-score of 90.41\%, and accuracy of 93.49\%. Decision Trees achieved relatively high cross-validation performance but exhibited larger declines in test-set metrics, particularly for AUPRC and MCC. Logistic Regression and Support Vector Machines demonstrated moderate predictive performance, with test AUROC values of 88.68\% and 89.81\%, respectively. Gaussian Naive Bayes, K-Nearest Neighbors, and the Multilayer Perceptron neural network achieved lower overall performance relative to the ensemble methods. KNN showed the weakest predictive performance, with a test AUROC of 77.86\% and accuracy of 74.42\%. Although the neural network outperformed KNN and Gaussian Naive Bayes, it did not achieve the performance of the tree-based ensemble models.

\begin{table}[htp!]
  \centering
  \caption{Performance Evaluation of Machine Learning Models for AD Classification with 95\% CI.}
  \label{tab:detailed_model_performance}
  \scriptsize
  \setlength{\tabcolsep}{2pt}
  \renewcommand{\arraystretch}{1.05}
  \resizebox{\textwidth}{!}{%
    \begin{tabular}{lcccccccccc}
      \toprule
       & \multicolumn{2}{c}{\textbf{AUC (\%)}}
       & \multicolumn{2}{c}{\textbf{F1 (\%)}}
       & \multicolumn{2}{c}{\textbf{AUPRC (\%)}}
       & \multicolumn{2}{c}{\textbf{MCC (\%)}}
       & \multicolumn{2}{c}{\textbf{Accuracy (\%)}} \\
      \cmidrule(lr){2-3} \cmidrule(lr){4-5} \cmidrule(lr){6-7} \cmidrule(lr){8-9} \cmidrule(lr){10-11}
      \textbf{Model} & CV & Test & CV & Test & CV & Test & CV & Test & CV & Test \\
      \midrule
      Logistic Regression & 89.76 $\pm$ 2.31 & 88.68 & 75.55 $\pm$ 4.24 & 74.00 & 83.73 $\pm$ 3.66 & 82.95 & 63.34 $\pm$ 6.25 & 60.09 & 83.40 $\pm$ 2.93 & 81.86 \\
      SVM                 & 89.08 $\pm$ 2.85 & 89.81 & 73.22 $\pm$ 3.65 & 75.96 & 83.16 $\pm$ 4.14 & 86.28 & 62.91 $\pm$ 5.86 & 64.23 & 83.32 $\pm$ 2.48 & 83.95 \\
      Decision Tree       & 90.19 $\pm$ 1.04 & 86.98 & 87.24 $\pm$ 1.27 & 82.65 & 80.52 $\pm$ 1.98 & 73.31 & 80.27 $\pm$ 2.00 & 72.70 & 90.92 $\pm$ 0.94 & 87.21 \\
      Random Forest       & \textbf{95.19 $\pm$ 2.21} & 94.26 & 89.40 $\pm$ 1.34 & 90.41 & 92.58 $\pm$ 2.73 & 92.67 & 84.51 $\pm$ 1.83 & 85.66 & 92.94 $\pm$ 0.84 & 93.49 \\
      Gaussian NB         & 85.66 $\pm$ 3.58 & 85.05 & 69.48 $\pm$ 6.00 & 67.53 & 77.54 $\pm$ 6.33 & 76.54 & 53.13 $\pm$ 9.62 & 49.43 & 78.59 $\pm$ 4.60 & 76.74 \\
      KNN                 & 76.50 $\pm$ 3.47 & 77.86 & 56.21 $\pm$ 4.32 & 57.69 & 63.16 $\pm$ 4.98 & 63.58 & 39.89 $\pm$ 5.50 & 41.31 & 73.86 $\pm$ 2.18 & 74.42 \\
      MLP  & 86.09 $\pm$ 2.40 & 87.41 & 71.41 $\pm$ 1.77 & 73.20 & 79.77 $\pm$ 3.92 & 82.63 & 57.01 $\pm$ 3.65 & 58.41 & 80.53 $\pm$ 1.89 & 80.93 \\
      Gradient Boosting   & 94.73 $\pm$ 2.00 & \textbf{94.64} & \textbf{91.10 $\pm$ 1.03} & \textbf{93.38} & \textbf{92.62 $\pm$ 2.13} & \textbf{93.78} & \textbf{86.30 $\pm$ 1.48} & \textbf{89.80} & \textbf{93.72 $\pm$ 0.69} & \textbf{95.35} \\
      \bottomrule
    \end{tabular}%
  }
  \vspace{4pt}

  \noindent
  \begin{minipage}{\textwidth}
    \raggedright
    \footnotesize
    \textit{Note:} Cross-validation (5-fold CV) and independent test cohort results are presented as Mean $\pm$ SD or absolute percentages. Bold values indicate the top-performing model within each evaluation setting.
  \end{minipage}

\end{table}

\begin{table}[htbp]
\centering
\caption{Comparison of Full Clinical and Diagnostic-Leakage--Resistant Models for AD Classification}
\label{tab:leakage_analysis}
\small
\begin{tabular}{llcccccc}
\toprule
\textbf{Model} & \textbf{Feature Set} &
\textbf{AUROC} & \textbf{AUPRC} &
\textbf{Sensitivity} & \textbf{Specificity} &
\textbf{F1} & \textbf{Brier} \\
\midrule
Gradient Boosting & Full clinical
& 0.946 & 0.938 & 0.928 & 0.968 & 0.934 & 0.052 \\

Gradient Boosting & Leakage-resistant
& 0.461 & 0.330 & 0.066 & 0.917 & 0.109 & 0.250 \\

Random Forest & Full clinical
& 0.943 & 0.927 & 0.868 & 0.971 & 0.904 & 0.086 \\

Random Forest & Leakage-resistant
& 0.468 & 0.342 & 0.013 & 0.968 & 0.026 & 0.236 \\
\bottomrule
\end{tabular}

\vspace{3pt}
\begin{minipage}{0.95\textwidth}
\footnotesize
\textit{Note:} The leakage-resistant models excluded MMSE, Functional Assessment, Activities of Daily Living (ADL), Memory Complaints, and Behavioral Problems. Lower Brier scores indicate better probabilistic prediction. AUROC indicates area under the receiver operating characteristic curve; AUPRC, area under the precision--recall curve.
\end{minipage}
\end{table}

Table~\ref{tab:leakage_analysis} demonstrates a substantial reduction in predictive performance after exclusion of diagnosis-proximal cognitive, functional, and behavioral variables. For Gradient Boosting, AUROC decreased from 0.946 to 0.461 and AUPRC from 0.938 to 0.330, while sensitivity declined from 0.928 to 0.066. Similarly, Random Forest AUROC decreased from 0.943 to 0.468, with sensitivity declining from 0.868 to 0.013. Brier scores also increased substantially in the leakage-resistant models, indicating poorer probabilistic prediction. Although specificity remained relatively high, the marked loss of sensitivity and discrimination indicates that the strong performance of the full models was largely driven by MMSE, Functional Assessment, ADL, Memory Complaints, and Behavioral Problems. Therefore, the full models are more appropriately interpreted as tools for concurrent AD classification and clinical risk stratification rather than prediction of preclinical or future AD.

\begin{figure}[htp!]
\centering
\includegraphics[width=0.85\linewidth]{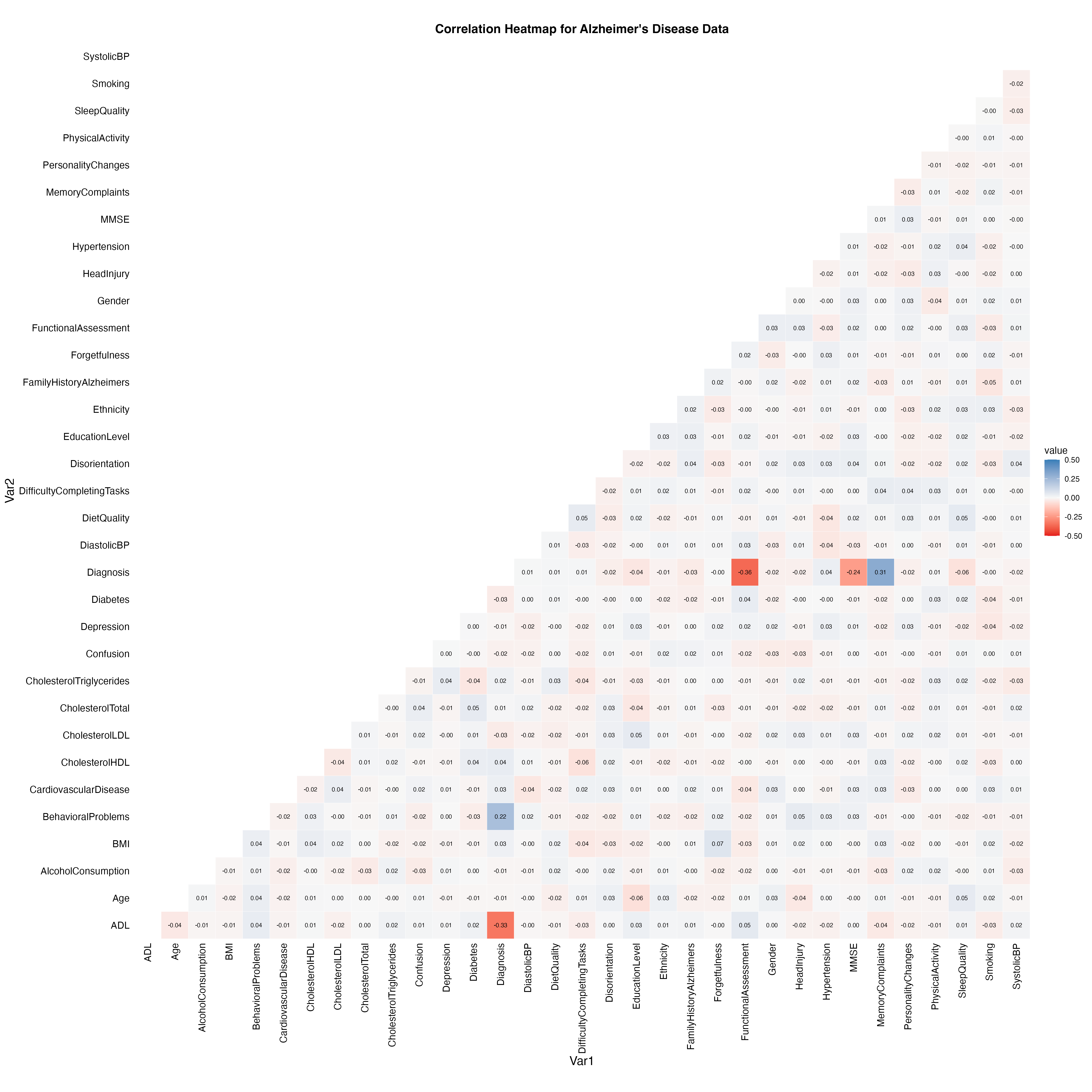}
\caption{Correlation heatmap of demographic, clinical, behavioral, cognitive, and laboratory variables in the AD dataset.}
\label{fig:corr_heatmap}
\end{figure}

Figure~\ref{fig:corr_heatmap} presents the correlation heatmap for the AD dataset, illustrating pairwise Pearson correlations among demographic, clinical, behavioral, cognitive, and laboratory variables. Overall, most correlations are weak to moderate, indicating limited global multicollinearity within the dataset. The strongest associations with the diagnosis variable are observed for Functional Assessment, ADL (Activities of Daily Living), MMSE, Memory Complaints, and Behavioral Problems, suggesting that cognitive impairment and decline in functional capacity are the most influential indicators of AD. Moderate correlations are also evident among related functional and cognitive measures, such as ADL, MMSE, and Functional Assessment. In contrast, demographic and metabolic variables, including cholesterol measures, blood pressure, and BMI, exhibit relatively low correlations with diagnosis and with one another.


\begin{figure}[htp!]
\centering
\includegraphics[width=0.95\linewidth]{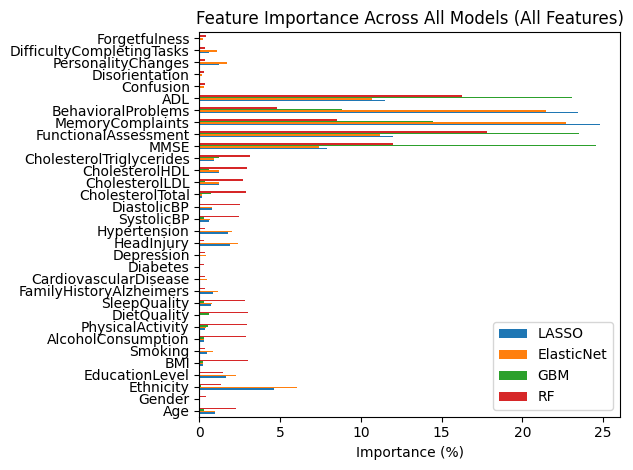}
\caption{Comparison of normalized feature importance across LASSO logistic regression, Elastic Net logistic regression, GBM, and RF models for AD classification. }
\label{fig:feature_importance_models}
\end{figure}

Figure~\ref{fig:feature_importance_models} presents the normalized feature importance rankings across four ML models, including LASSO logistic regression, Elastic Net logistic regression, GBM, and RF Across all models, cognitive and functional measures consistently emerged as the most influential predictors of AD diagnosis. These variables contributed substantially more predictive information than demographic, cardiovascular, metabolic, or lifestyle-related features. Although the overall importance patterns were consistent across models, some differences were observed in how each modeling framework distributed feature importance. The linear models, particularly LASSO and Elastic Net, concentrated importance more heavily on a smaller subset of variables, with especially strong weighting assigned to MemoryComplaints and BehavioralProblems. In contrast, the ensemble-based models, including GBM and Random Forest, distributed predictive importance more broadly across related cognitive and functional variables. Variables related to lipid metabolism, including cholesterol HDL, cholesterol LDL, triglycerides, and total cholesterol, demonstrated modest but detectable contributions across several models. Similarly, lifestyle and vascular factors such as physical activity, sleep quality, hypertension, and BMI exhibited relatively low predictive importance compared with the dominant cognitive and behavioral measures. Demographic variables, including age, sex, ethnicity, and education level, generally contributed limited predictive value after accounting for the functional and cognitive features.

\begin{table}[htp!]
\centering
\caption{Comparison of feature selection method performance using several metrics in AD prediction.}
\label{tab:model_performance}
\begin{tabular}{lccccc}
\hline
Model & AUROC & AUPRC & Sensitivity & Specificity & Precision \\
\hline
LASSO Logistic Regression & 88.8\% & 82.9\% & 76.3\% & 86.3\% & 75.3\% \\
Elastic Net Logistic Regression & 88.8\% & 82.9\% & 74.3\% & 87.1\% & 75.8\% \\
Gradient Boosting Machines & 94.7\% & 93.8\% & 92.1\% & 95.7\% & 92.1\% \\
Random Forest & 93.9\% & 92.6\% & 90.1\% & 97.1\% & 94.5\% \\
\hline
\end{tabular}
\end{table}
Table~\ref{tab:model_performance} summarizes the predictive performance of the four ML models evaluated for AD classification. This model demonstrated strong balance between sensitivity (92.1\%) and specificity (95.7\%), suggesting robust classification performance with relatively few false negatives and false positives. Random Forest produced similarly strong results, with an auROC of 93.9\% and the highest specificity (97.1\%) and precision (94.5\%) among all models. The high specificity indicates that the Random Forest model was particularly effective at correctly identifying non-Alzheimer’s cases, while the elevated precision reflects a low false-positive rate. In contrast, LASSO Logistic Regression and Elastic Net Logistic Regression exhibited lower predictive performance relative to the ensemble models, although both still achieved respectable discrimination with AUROC values of 88.8\%. The comparable performance of LASSO and Elastic Net suggests that the dataset contains only moderate collinearity among predictors, limiting the additional advantage provided by Elastic Net regularization. Both linear models demonstrated lower sensitivity and precision compared with the ensemble approaches. 

\begin{figure}[htp!]
\centering
\includegraphics[width=0.90\linewidth]{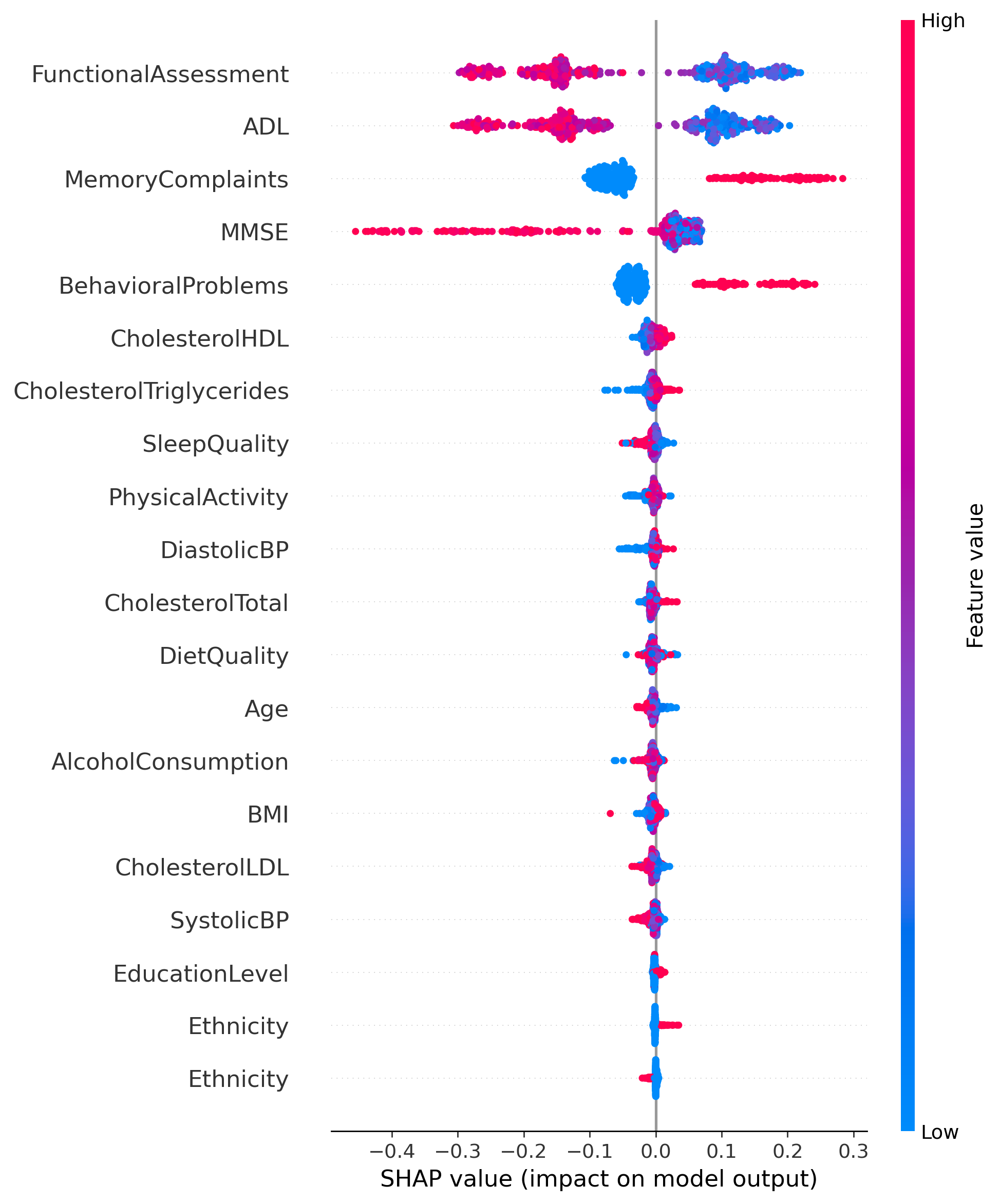}
\caption{SHAP summary (beeswarm) plot illustrating the distribution and directional impact of individual features on AD prediction in the Random Forest model. Each point represents an individual observation, with color indicating the relative feature value (blue = low, red = high). Positive SHAP values indicate increased predicted probability of AD, whereas negative SHAP values indicate reduced predicted probability.}
\label{fig:shap_summary}
\end{figure}

\begin{figure}[htbp]
\centering
\includegraphics[width=0.90\linewidth]{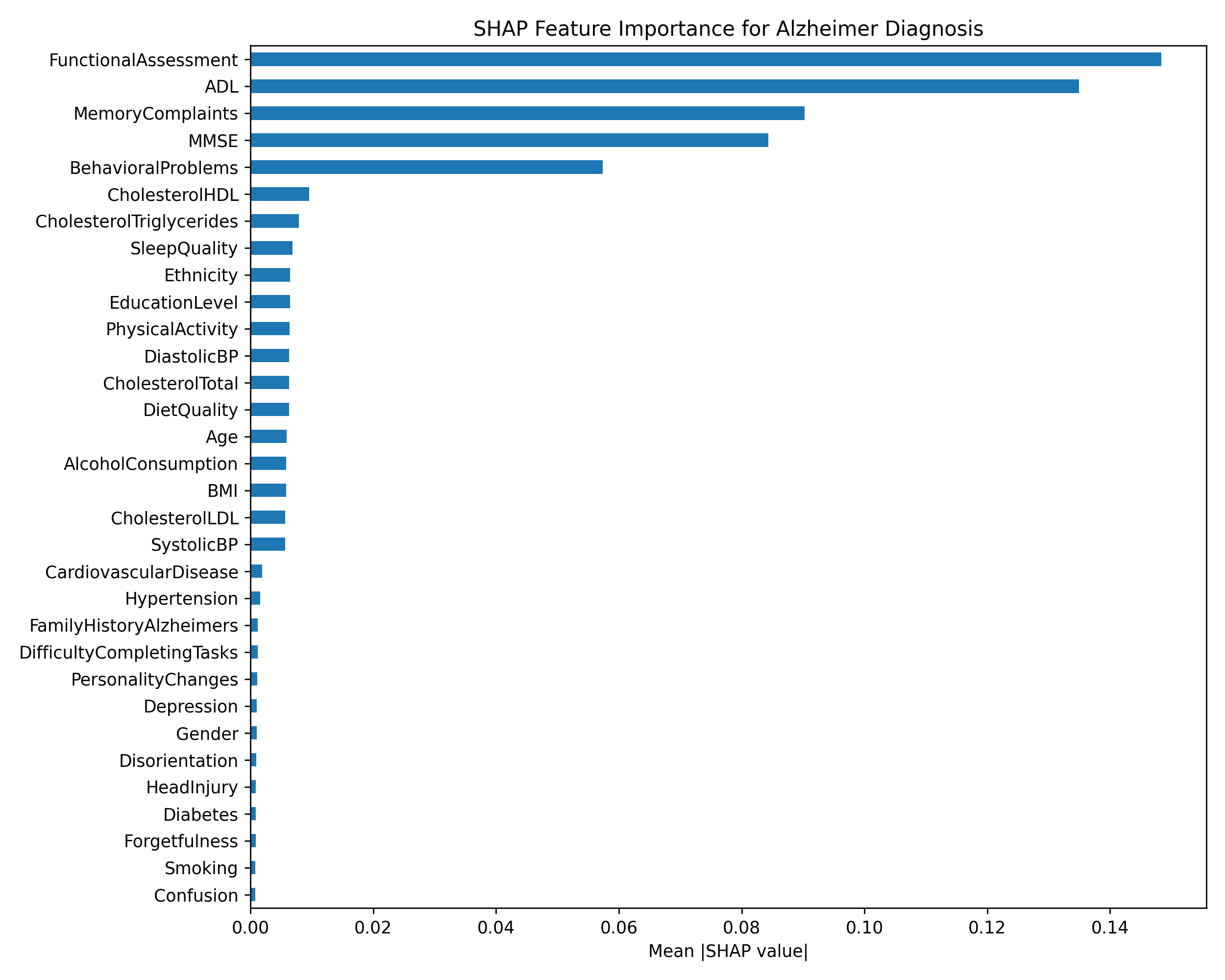}
\caption{Global SHAP feature importance ranking for AD classification based on the Random Forest model. Mean absolute SHAP values quantify the average contribution of each variable to the model prediction across all observations.}
\label{fig:shap_importance}
\end{figure}
Figures~\ref{fig:shap_summary} and~\ref{fig:shap_importance} summarize both the global and individual-level contributions of predictors to AD classification.
The SHAP feature importance plot identified Functional Assessment as the most influential predictor, followed by ADL, Memory Complaints, MMSE, and Behavioral Problems. These findings indicate that measures reflecting cognitive decline, reduced functional independence, and behavioral impairment contributed most strongly to model predictions. In contrast, demographic variables, vascular risk factors, and metabolic biomarkers demonstrated substantially smaller SHAP contributions, suggesting comparatively limited predictive influence after accounting for cognitive and functional variables. The SHAP summary plot further illustrated the directional effects of individual predictors on AD classification. Lower Functional Assessment, ADL, and MMSE values were associated with positive SHAP values, corresponding to an increased predicted probability of AD. Conversely, higher values for these variables were generally associated with negative SHAP values, indicating a lower predicted disease risk. The presence of Memory Complaints and Behavioral Problems similarly shifted predictions toward an increased AD probability.

\begin{figure*}[htp!]
\centering
\includegraphics[width=\textwidth]{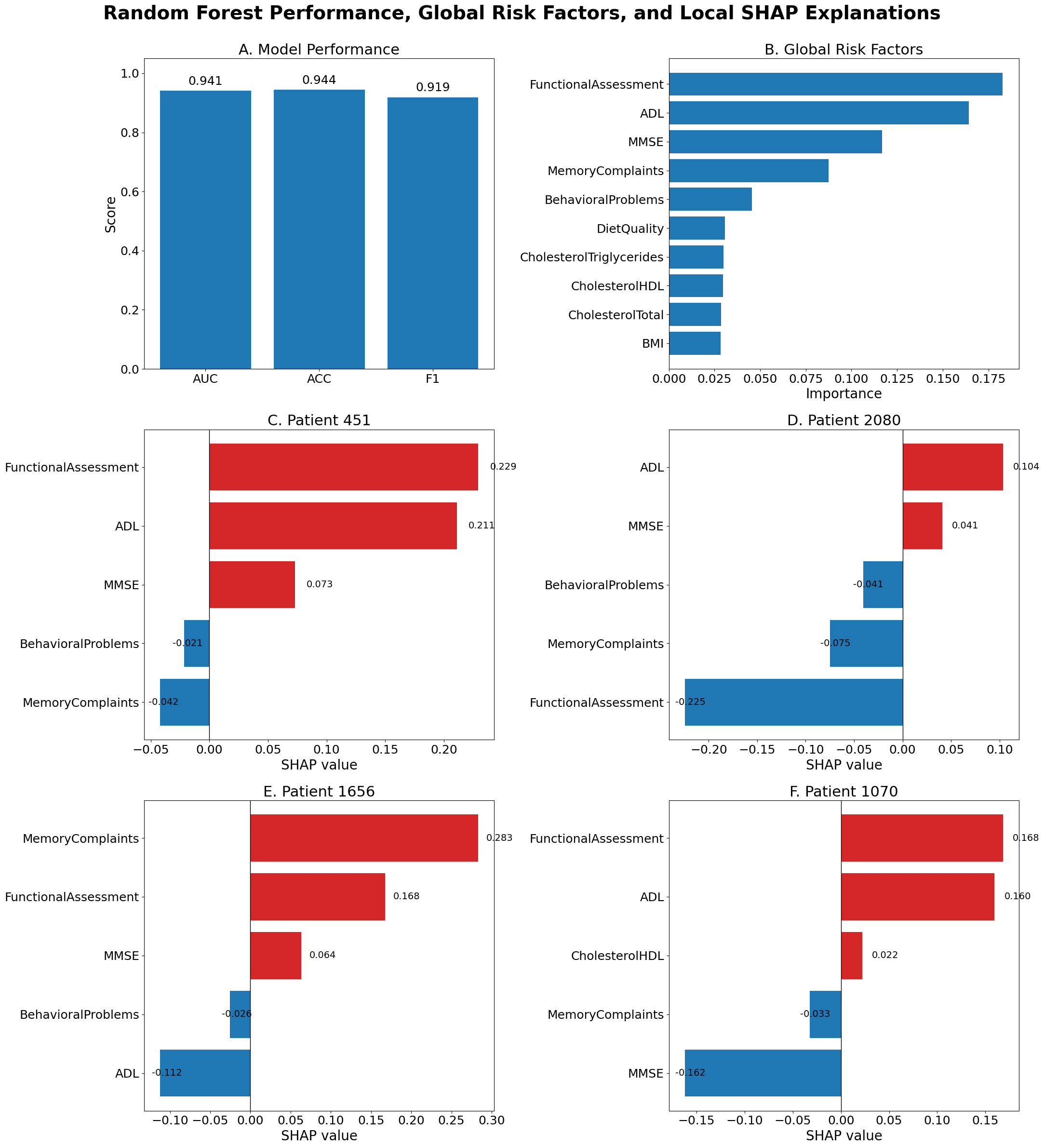}
\caption{
Global and local explainability analysis of the Random Forest model for AD prediction. 
}
\label{fig:rf_shap_global_local}
\end{figure*}

Figure~\ref{fig:rf_shap_global_local} summarizes both the predictive performance and explainability analyses of the Random Forest classifier. The model demonstrated excellent discrimination, achieving an AUC of 0.941, an accuracy of 0.944, and an F1-score of 0.919, indicating robust classification performance for AD prediction. Random Forest importance reproduced the ordering obtained from LASSO, Elastic Net, Gradient Boosting and SHAP, suggesting that cognitive impairment and functional decline are the primary determinants of AD classification. In contrast, metabolic and lifestyle-related variables, including cholesterol measures, diet quality, and BMI, demonstrated substantially lower importance. Patient-level SHAP analyses revealed considerable heterogeneity in individual risk profiles despite the consistency of global feature rankings. For Patient 451, Functional Assessment and ADL were the strongest contributors to increased predicted AD risk, whereas Memory Complaints and Behavioral Problems reduced the model prediction. In contrast, Patient 2080 exhibited a markedly different pattern, with Functional Assessment contributing negatively to risk while ADL and MMSE contributed positively. For Patient 1656, Memory Complaints represented the dominant risk factor, whereas ADL showed a protective contribution. Similarly, Patient 1070 demonstrated strong positive contributions from Functional Assessment and ADL, while MMSE reduced the predicted risk.
The concordance between global feature importance and local SHAP explanations supports the reliability and interpretability of the Random Forest model. While Functional Assessment, ADL, MMSE, Memory Complaints, and Behavioral Problems consistently emerged as the most important predictors at the population level, their relative contributions varied substantially across individuals.

\begin{figure*}[htp!]
\centering
\includegraphics[width=\textwidth]{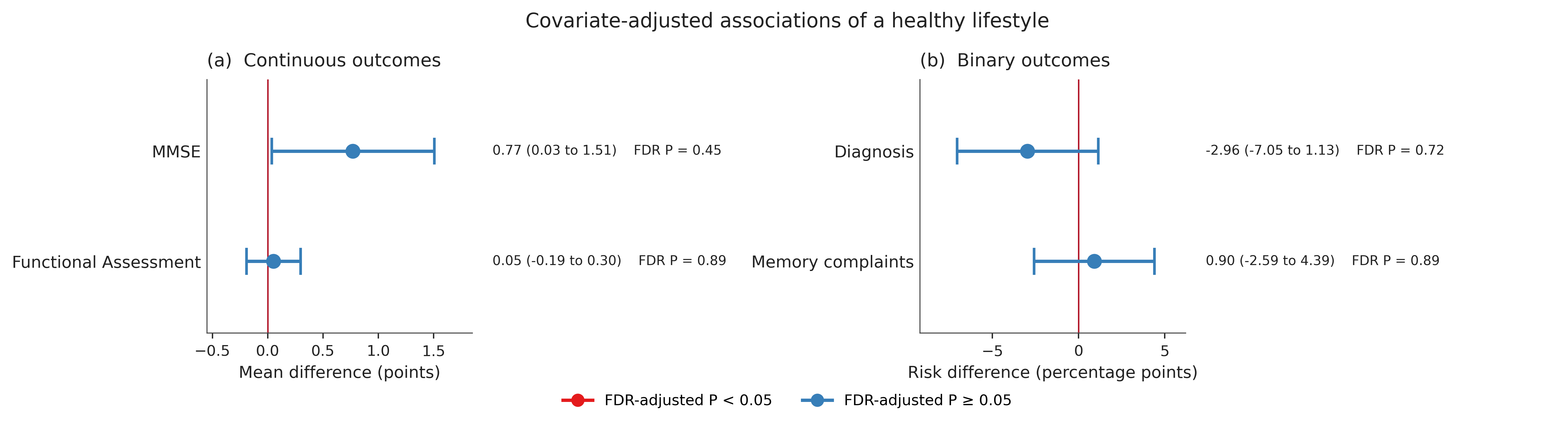}
\caption{Covariate-adjusted associations of a healthy lifestyle with four outcomes. Panel (a) shows mean differences in points; panel (b) shows risk differences in percentage points. $P$ values are Benjamini--Hochberg adjusted across all prespecified exposure--outcome contrasts. No contrast met the FDR threshold.}
\label{fig:covariate-ad assocaition}
\end{figure*}

The healthy-lifestyle and comparison groups were balanced on the 13 baseline covariates
(all $\lvert$SMD$\rvert < 0.1$) (Figure~\ref{fig:covariate-ad assocaition}). After Benjamini--Hochberg adjustment across the
prespecified contrasts, a healthy lifestyle was not associated with any of the four
outcomes.

\begin{table}[htbp]
\centering
\caption{Causal associations of a healthy lifestyle (score $\geq 2$) with AD--related outcomes.}
\label{tab:causal-primary}
\begin{tabular}{lcccc}
\toprule
Outcome & Estimate & 95\% CI & $P$ & FDR-adjusted $P$ \\
\midrule
MMSE, points & $+0.77$ & 0.03 to 1.51 & 0.040 & 0.45 \\
Diagnosis, risk difference & $-0.030$ & $-0.071$ to 0.011 & 0.16 & 0.72 \\
Memory complaints, risk difference & $+0.009$ & $-0.026$ to 0.044 & 0.61 & 0.89 \\
Functional Assessment, points & $+0.05$ & $-0.19$ to 0.30 & 0.68 & 0.89 \\
\bottomrule
\end{tabular}
\begin{flushleft}
\footnotesize
\textit{Notes:} CI = confidence interval; FDR = false discovery rate. FDR-adjusted P values use the Benjamini–Hochberg procedure across all 22 exposure–outcome contrasts. Continuous outcomes used partially linear double machine learning. Binary outcomes used augmented inverse-probability weighting. Estimates are covariate-adjusted associations, not randomized effects. Component and dose analyses are reported separately.
\end{flushleft}
\end{table}

As shown in Table~\ref{tab:causal-primary}, the healthy-lifestyle group had a modestly higher MMSE score ($+0.77$ points; 95\% CI, 0.03--1.51), although this association did not remain significant after FDR adjustment ($P_{\mathrm{FDR}}=0.45$). The estimated risk difference for AD diagnosis was $-0.030$ (95\% CI, $-0.071$ to 0.011), suggesting a lower estimated risk but substantial uncertainty. No meaningful associations were observed for memory complaints or Functional Assessment. Overall, none of the four primary outcome associations remained significant after correction for multiple comparisons.

To evaluate the consistency of findings across statistical, predictive, explainability, and causal inference frameworks, we performed a multiagent consensus analysis integrating outputs from the Statistical Association Agent, Machine Learning Agent, Explainability Agent, and Causal Inference Agent. Variables supported by multiple agents were considered more robust candidates for AD risk stratification than variables identified by a single analytical approach.
As shown in Table~\ref{tab:multiagent_consensus}, Functional Assessment, ADL, and MMSE demonstrated the highest level of agreement across all analytical agents. These variables were consistently associated with AD in conventional statistical analyses, identified as highly important predictors by ML models, ranked among the strongest contributors in SHAP explainability analyses, and exhibited meaningful relationships in causal inference analyses. Memory Complaints and Behavioral Problems were also consistently identified by statistical, ML, and explainability agents, although they demonstrated weaker support from causal inference analyses. In contrast, demographic, metabolic, and cardiovascular variables generally exhibited lower consensus across agents, suggesting comparatively limited influence on disease classification.

\begin{table}[htbp]
\centering
\caption{Multiagent consensus analysis integrating statistical association, ML, explainability, and causal inference results. Variables identified by multiple analytical agents were considered robust determinants of AD risk.}
\label{tab:multiagent_consensus}
\small
\begin{tabular}{lccccp{1.8cm}}
\toprule
\textbf{Variable} &
\textbf{Statistical} &
\textbf{ML} &
\textbf{SHAP} &
\textbf{DML} &
\textbf{Consensus} \\
\midrule
FunctionalAssessment & \checkmark & \checkmark & \checkmark & \checkmark & High \\
ADL & \checkmark & \checkmark & \checkmark & \checkmark & High \\
MMSE & \checkmark & \checkmark & \checkmark & \checkmark & High \\
MemoryComplaints & \checkmark & \checkmark & \checkmark & -- & Moderate \\
BehavioralProblems & \checkmark & \checkmark & \checkmark & -- & Moderate \\
SleepQuality & -- & \checkmark & \checkmark & \checkmark & Moderate \\
DietQuality & -- & \checkmark & -- & \checkmark & Low \\
PhysicalActivity & -- & \checkmark & -- & \checkmark & Low \\
CholesterolHDL & \checkmark & \checkmark & \checkmark & -- & Moderate \\
BMI & -- & \checkmark & \checkmark & -- & Low \\
Age & -- & \checkmark & -- & -- & Low \\
Hypertension & \checkmark & -- & -- & -- & Low \\
\bottomrule
\end{tabular}
\end{table}

\section{Discussions}
This study shows that structured clincal data can support AD risk stratification when prediction, explanation and causal analysis are kept in one pipeline. Overall, the results in Table~\ref{tab:model_performance} demonstrate that ensemble learning methods, particularly Gradient Boosting reached a test AUROC of 94.6\%, and Random Forest reached the highest specificity at 97.1\%. The improved performance of these models likely reflects their ability to model nonlinear interactions and higher-order dependencies among cognitive, behavioral, and functional predictors \cite{cutler2012random,natekin2013gradient}. Cross validation and independent test results were close for both models, which indicates stable performance and limited overfitting. Moreover, the results in Table~\ref{tab:ad_full_summary} indicate that cognitive impairment, reduced functional capacity, and behavioral symptoms are the dominant characteristics associated with AD in this cohort. These findings are highly consistent with the ML feature-importance analyses, including Random Forest, Gradient Boosting Machines, LASSO, Elastic Net, and SHAP analyses, all of which identified MMSE, Functional Assessment, ADL, memory complaints, and behavioral problems as the most influential predictors of AD diagnosis. At the same time, patient-level SHAP profiles varied in both magnitude and direction. A variable that increased predicted risk for one person could reduce it for another. Global ranking is therefore not a substitute for individual explanation. Cross-fitted DML did not identify an FDR-adjusted association between the lifestyle exposure and MMSE, Functional Assessment, diagnosis, or memory complaints.
The lifestyle module therefore adds no association alongside the risk stratum.

Moreover, to assess potential diagnostic leakage, we conducted a prespecified sensitivity analysis excluding variables that may directly reflect clinically manifest AD, including MMSE, Functional Assessment, activities of daily living, memory complaints, and behavioral problems. Models were retrained using demographic, lifestyle, medical-history, cardiovascular, and metabolic predictors only. All preprocessing and model fitting were performed exclusively within training partitions, and the held-out test set remained isolated until final evaluation. Performance of the leakage-resistant models was compared with that of the full clinical models to quantify the contribution of diagnosis-proximal features to discrimination.
Our findings agree with earlier explainable ML work in AD. Alatrany et al. reported strong classification and progression prediction using a compact set of clinical variables \cite{alatrany2024explainable}, and Kavitha et al. showed that MMSE scores and volumetric measures support early stage prediction \cite{kavitha2022early}. Shaikh et al. found that multimodal imaging models can exceed 95\% accuracy \cite{shaikh2025deep}, yet such pipelines depend on MRI and PET, which remain costly and unavailable in many low and middle income regions \cite{frisoni2025new,odusami2024machine}. Our results suggest that structured clinical, cognitive and functional data alone can reach comparable discrimination, which matters for scalable screening. Antor et al. warned that Random Forest may overfit small high dimensional datasets \cite{bari2021comparative}, and the close agreement between our cross validation and test results suggests that this risk was controlled at the present sample size. Most previous explainability work in this field stops at global rankings \cite{samek2019explainable,angelov2021explainable}. By reporting patient level SHAP profiles we show that the same five variables act in different directions for different individuals, which supports a shift from population scores toward personalized explanation. Our causal analyses follow the direction taken by Jiang et al. for dementia drug costs \cite{jiang2025causal}, You et al. for dementia risk screening \cite{you2022development} and Yu et al. for causal networks in dementia \cite{yu2025investigating}, and they reinforce the argument that predictive weight and modifiability are separate properties of a variable \cite{prosperi2020causal,petinrin2026causal}. 
The main strength of this work is the integration of statistical association, prediction, multi method explainability and causal estimation within one modular multiagent pipeline, which improves reproducibility of each analytical step \cite{li2026agentic,angelov2021explainable}. Still, several limitations should be noted. The data are public and cross sectional \cite{kharoua_2024}, so all estimates are covariate adjusted associations rather than randomized effects under standard identification assumptions \cite{chernozhukov2018double,petersen2014causal}. The dataset contains no missing values and no imaging or fluid biomarkers, so it is cleaner than most clinical populations and performance is probably optimistic relative to prospective use \cite{frisoni2025new}. We did not perform external validation, so generalisability to other health systems and ethnic distributions is unknown. The lifestyle score was formed by median splits of three variables, which is coarse and may hide dose response patterns. Finally, the dominant predictors sit close to the diagnostic criteria themselves \cite{arevalo2021mini}, so the models are best understood as tools for confirming and stratifying clinically visible disease rather than for preclinical detection \cite{tahami2022alzheimer,karlawish2011addressing}.
The high specificity and precision of Random Forest make it suitable for community screening, where false positives generate avoidable anxiety and downstream cost. More importantly, the pipeline returns two distinct objects to the clinician: a risk estimate accompanied by an individual-level explanation, and a short list of exposures for which causal evidence exists. Presenting these separately is what allows a strong predictor to be used for stratification without being mistaken for a treatment target \cite{abecassis2025prediction,prosperi2020causal}. 

Overall, the term agent refers to a predefined analytical module with a specific computational responsibility rather than an autonomous or large language model (LLM)–based agent. The framework does not perform independent reasoning, autonomous decision-making, or unsupervised clinical actions. Instead, the agents operate within a fixed, reproducible pipeline in which outputs from one analytical module are passed to subsequent modules according to prespecified procedures.
The framework comprised coordinated modules for data preparation and preprocessing, machine learning model development and evaluation, risk-factor identification, and model interpretation. The Data and Preprocessing Agents prepared predictors and the diagnostic outcome; the Model and Evaluation Agents trained and compared supervised classifiers and quantified predictive performance; the Risk Factor Agent integrated global Random Forest importance with patient-level SHAP explanations; and the Interpretability Analysis Agent organized these outputs into population-level and individualized risk profiles. A separate causal inference component used double machine learning to evaluate prespecified lifestyle exposures and distinguish predictive importance from evidence regarding potentially modifiable factors.
Thus, the multiagent terminology describes the functional decomposition and coordination of specialized analytical modules, rather than autonomous agentic AI. This modular design was intended to improve reproducibility, auditability, and transparency by maintaining explicit boundaries between data processing, prediction, explainability, and causal association analysis for risk factors.

\section{Conclusions}
We developed and evaluated an interpretable ML framework for AD risk stratification using structured clinical data from 2,149 older adults. The framework combines ensemble prediction, multi method explainability, DML for lifestyle exposures, and a modular multiagent architecture within a single workflow. Three findings stand out. First, gradient boosting and Random Forest achieved strong internal discrimination, and the high specificity of Random Forest makes it well suited to settings where false positives carry real cost. Second, functional assessment, ADL, MMSE, memory complaints and behavioral problems were identified as the leading predictors by every analytical method we applied, yet patient level SHAP profiles varied widely in both magnitude and direction. Individual explanation therefore adds information that a population level ranking cannot provide. Third, a healthy lifestyle was associated with a small improvement in global cognition but not with the binary diagnosis after correction for multiple testing, which shows that a strong predictor and a modifiable target are not the same thing \cite{abecassis2025prediction,prosperi2020causal}.
These results were obtained in a single public cross sectional cohort without external validation, so they should be read as evidence of feasibility rather than of clinical readiness. Within that limit, the framework offers a transparent alternative to black box classification. It is intended to support risk communication, targeted follow up and discussion of modifiable behaviors, not to replace clinical judgment.
Four directions follow directly from the limitations of this study. The first priority is external validation in independent cohorts from different health systems and with different ethnic distributions, since generalisability cannot be assessed from a single dataset. The second is longitudinal extension. Cross sectional data cannot establish temporal ordering, and repeated measures would allow dynamic prediction of conversion and progression rather than classification of prevalent disease \cite{zhang2012predicting,you2022development}. The third direction is richer input data. Adding fluid biomarkers such as plasma p-tau along with imaging measures would test whether the framework can detect risk before functional decline becomes clinically visible, which is where the present model is weakest \cite{frisoni2025new,safi2025identification}. Naturally graded lifestyle exposures should also replace the median splits used here so that dose response patterns can be examined, and larger samples would give the causal forest analyses enough power to detect the effect heterogeneity we could not resolve \cite{athey2019generalized,battocchi2019econml}. The fourth direction is deployment. Integrating the multiagent pipeline into a clinical decision support system would allow prospective evaluation of whether interpretable output actually changes clinician behavior and patient outcomes, which is the test that matters for informatics practice \cite{adlung2021machine,beam2018big}.

\subsubsection*{Acknowledgments} The authors are thankful to the unknown reviewers and the ASU Writing and research computing center.

\subsubsection*{Data availability:} The cleaned AD dataset will be available on request, and the associated analysis code is publicly available at the project GitHub repository at
\url{https://github.com/FahadMostafa91/Alzheimer-s_Disease_Study}.

\subsubsection*{Declaration of Interests}

The authors have no conflicts of interest to report.

\subsubsection*{Ethics Approval}

There is no ethical approval needed due to the use of simulated and publicly available data.

\subsubsection*{Author's Contribution} All Authors contributed equally. 
\subsubsection*{Funding Statement}

The authors do not have any funding to report.

\subsubsection*{Clinical Trial Registration}

The authors did not use clinical trial data directly. The authors used publicly available data with proper references in the text.

\subsubsection*{Generative AI statement}

The author(s) declare that no Generative AI was used in the creation of this manuscript.

\section*{Appendix}
\begin{table}[htp!]
\centering
\caption{List of abbreviations.}
\label{tab:abbreviations}
\small
\begin{tabular}{@{}ll@{}}
\toprule
Abbreviation & Definition \\
\midrule
AD & Alzheimer's disease \\
ADL & Activities of daily living \\
AIPW & Augmented inverse-probability weighting \\
APOE4 & Apolipoprotein $\varepsilon$4 \\
APP & Amyloid precursor protein \\
ATE & Average treatment effect \\
AUPRC & Area under the precision--recall curve \\
AUROC & Area under the receiver operating characteristic curve \\
A$\beta$ & Amyloid-beta \\
BH & Benjamini--Hochberg (procedure) \\
BMI & Body mass index \\
CATE & Conditional average treatment effect \\
CI & Confidence interval \\
CV & Cross-validation \\
DML & Double machine learning \\
EHR & Electronic health record \\
FDR & False discovery rate \\
GBM & Gradient boosting machines \\
Grad-CAM & Gradient-weighted class activation mapping \\
IRM & Interactive regression model \\
KNN & K-nearest neighbors \\
LASSO & Least absolute shrinkage and selection operator \\
LIME & Local interpretable model-agnostic explanations \\
LLM & Large language model \\
MCC & Matthews correlation coefficient \\
MCI & Mild cognitive impairment \\
ML & Machine learning \\
MLP & Multilayer perceptron \\
MMSE & Mini-Mental State Examination \\
MRI & Magnetic resonance imaging \\
NIA-AA & National Institute on Aging--Alzheimer's Association \\
nWBV & Normalized whole brain volume \\
OR & Odds ratio \\
PET & Positron emission tomography \\
PLR & Partially linear regression \\
PSEN1 & Presenilin 1 \\
PSEN2 & Presenilin 2 \\
p-tau & Phosphorylated tau \\
RAG & Retrieval-augmented generation \\
RBF & Radial basis function \\
RF & Random Forest \\
RR & Relative risk \\
SHAP & SHapley additive explanations \\
SMD & Standardized mean difference \\
SVM & Support vector machine \\
XAI & Explainable artificial intelligence \\
\bottomrule
\end{tabular}
\begin{flushleft}
\footnotesize
DML estimators (partially linear regression; interactive regression model with AIPW) are defined in the Methods section.
\end{flushleft}
\end{table}

The Algorithm-1 below integrates data preprocessing, machine learning model development and cross-validation, global and patient-specific explainability, double machine learning (DML), multiagent analytical agreement, and diagnostic-leakage sensitivity analysis within a unified framework. Each component operates as a predefined analytical module, allowing predictive performance, individualized explanations, and lifestyle-related associations to be evaluated separately and subsequently integrated into a clinically interpretable output.

\subsection*{Algorithm 1: Modular Multiagent Framework for AD Risk Analysis}

Let the observed dataset be
\[
\mathcal{D}=\{(\mathbf{x}_i,y_i)\}_{i=1}^{N},
\qquad N=2149,
\]
where $\mathbf{x}_i\in\mathbb{R}^{p}$ denotes the demographic, lifestyle,
clinical, cognitive, functional, and behavioral characteristics of participant
$i$, and
\[
y_i=
\begin{cases}
1, & \text{Alzheimer disease},\\
0, & \text{{non-AD}}.
\end{cases}
\]

The proposed framework can be represented as a sequence of coordinated
analytical mappings,
\[
\mathcal{D}
\xrightarrow{\mathcal{A}_{D}}
\widetilde{\mathcal{D}}
\xrightarrow{\mathcal{A}_{M}}
\widehat{f}^{\,*}
\xrightarrow{\mathcal{A}_{R}}
\{\mathcal{I}_{G},\mathcal{I}_{L}\}
\xrightarrow{\mathcal{A}_{C}}
\widehat{\boldsymbol{\theta}}
\xrightarrow{\mathcal{A}_{I}}
\mathcal{O},
\]
where $\mathcal{A}_{D}$ is the data/preprocessing agent,
$\mathcal{A}_{M}$ is the model and evaluation agent,
$\mathcal{A}_{R}$ is the risk-factor/explainability agent,
$\mathcal{A}_{C}$ is the causal-association module, and
$\mathcal{A}_{I}$ integrates the analytical outputs. These agents are
predefined computational modules rather than autonomous or LLM-based agents.

\paragraph{Step 1: Data preprocessing.}
For each continuous predictor $X_j$, standardization is performed using
training-set parameters:
\[
Z_{ij}=\frac{X_{ij}-\widehat{\mu}_{j,\mathrm{train}}}
{\widehat{\sigma}_{j,\mathrm{train}}}.
\]
Categorical variables are transformed using one-hot encoding. All
preprocessing parameters are estimated exclusively from the corresponding
training partition to prevent information leakage.

The dataset is partitioned using stratified sampling:
\[
\mathcal{D}
=
\mathcal{D}_{\mathrm{train}}
\cup
\mathcal{D}_{\mathrm{val}}
\cup
\mathcal{D}_{\mathrm{test}},
\]
with
\[
|\mathcal{D}_{\mathrm{train}}|:|\mathcal{D}_{\mathrm{val}}|:
|\mathcal{D}_{\mathrm{test}}|
=
0.60:0.20:0.20.
\]

\paragraph{Step 2: Predictive model development.}
Let
\[
\mathcal{M}
=
\{\mathrm{LR},\mathrm{SVM},\mathrm{DT},\mathrm{RF},
\mathrm{GNB},\mathrm{KNN},\mathrm{MLP},\mathrm{GBM}\}
\]
denote the candidate classifier set. For model $m\in\mathcal{M}$ with
hyperparameter vector $\lambda_m$, the fitted classifier is

\[
\widehat{f}_{m,\lambda_m}
=
\arg\min_{f\in\mathcal{F}_m}
\left[
\frac{1}{n_{\mathrm{train}}}
\sum_{i\in\mathcal{D}_{\mathrm{train}}}
\mathcal{L}\{y_i,f(\mathbf{x}_i)\}
+
\Omega_m(f;\lambda_m)
\right],
\]
where $\mathcal{L}$ denotes the model-specific classification loss and
$\Omega_m$ denotes model-specific regularization or complexity control.

For participant $i$, the estimated AD probability is
\[
\widehat{p}_{im}
=
P(Y_i=1\mid\mathbf{x}_i;\widehat{f}_m),
\]
and the binary prediction at threshold $c=0.5$ is
\[
\widehat{y}_{im}
=
\mathbb{I}(\widehat{p}_{im}\geq 0.5).
\]

\paragraph{Step 3: Cross-validation and model selection.}
For $K=5$ stratified folds, let
\[
\mathcal{D}_{\mathrm{train}}
=
\bigcup_{k=1}^{K}\mathcal{D}^{(k)}.
\]
For performance measure $Q$, the cross-validation estimate is
\[
\overline{Q}_{m}
=
\frac{1}{K}\sum_{k=1}^{K}
Q\left(
\mathbf{y}^{(k)},
\widehat{\mathbf{p}}_{m}^{(k)}
\right),
\]
with variability
\[
SD(Q_m)
=
\sqrt{
\frac{1}{K-1}
\sum_{k=1}^{K}
\left(Q_m^{(k)}-\overline{Q}_m\right)^2
}.
\]

The evaluation vector for model $m$ is
\[
\mathbf{Q}_{m}
=
\left(
\mathrm{AUROC}_m,
\mathrm{AUPRC}_m,
F_{1,m},
\mathrm{MCC}_m,
\mathrm{Accuracy}_m
\right).
\]

The final model is selected according to validation and cross-validation
performance,
\[
m^{*}
=
\arg\max_{m\in\mathcal{M}}
\mathcal{S}(\mathbf{Q}_{m}),
\]
where $\mathcal{S}(\cdot)$ represents the prespecified model-selection
criterion. The untouched test cohort is subsequently used for final
performance estimation.

\paragraph{Step 4: Global risk-factor identification.}
For tree-based models, let $I_j^{RF}$ denote the Random Forest importance
of predictor $X_j$. For penalized logistic regression, the LASSO estimator
is

\[
\widehat{\boldsymbol{\beta}}_{\mathrm{LASSO}}
=
\arg\min_{\boldsymbol{\beta}}
\left[
-\ell(\boldsymbol{\beta})
+
\lambda\sum_{j=1}^{p}|\beta_j|
\right],
\]
whereas Elastic Net is defined by

\[
\widehat{\boldsymbol{\beta}}_{\mathrm{EN}}
=
\arg\min_{\boldsymbol{\beta}}
\left[
-\ell(\boldsymbol{\beta})
+
\lambda
\left\{
\alpha\sum_{j=1}^{p}|\beta_j|
+
\frac{1-\alpha}{2}
\sum_{j=1}^{p}\beta_j^2
\right\}
\right].
\]

Normalized feature importance can be expressed as
\[
I_{jm}^{*}
=
\frac{|I_{jm}|}
{\sum_{\ell=1}^{p}|I_{\ell m}|},
\qquad
\sum_{j=1}^{p}I_{jm}^{*}=1.
\]

\paragraph{Step 5: Global and local SHAP explanations.}
For the selected model $f$, the prediction for participant $i$ is decomposed as

\[
f(\mathbf{x}_i)
=
\phi_0+\sum_{j=1}^{p}\phi_{ij},
\]
where $\phi_0=E[f(X)]$ is the baseline prediction and $\phi_{ij}$ is the
SHAP contribution of feature $j$ for participant $i$.

The exact Shapley contribution is

\[
\phi_{ij}
=
\sum_{S\subseteq F\setminus\{j\}}
\frac{|S|!(p-|S|-1)!}{p!}
\left[
f_{S\cup\{j\}}(\mathbf{x}_i)
-
f_S(\mathbf{x}_i)
\right].
\]

Global SHAP importance is defined as

\[
G_j
=
\frac{1}{N}
\sum_{i=1}^{N}
|\phi_{ij}|.
\]

Thus, $G_j$ measures population-level importance, whereas
$\boldsymbol{\phi}_i=(\phi_{i1},\ldots,\phi_{ip})$ provides an individualized
risk profile.

\paragraph{Step 6: Lifestyle exposure construction.}
Let
\[
S_i,\;D_i,\;P_i\in\{0,1\}
\]
represent favorable sleep quality, diet quality, and physical activity,
respectively. The composite lifestyle score is

\[
L_i=S_i+D_i+P_i,
\qquad L_i\in\{0,1,2,3\}.
\]

The primary healthy-lifestyle exposure is

\[
T_i=\mathbb{I}(L_i\geq2).
\]

\paragraph{Step 7: Double machine learning.}
Let $X_i^{C}$ denote the baseline confounder vector. For a continuous outcome
$Y_i$, estimate nuisance functions

\[
g_0(X_i^{C})=E(Y_i\mid X_i^{C}),
\qquad
m_0(X_i^{C})=E(T_i\mid X_i^{C}).
\]

Using cross-fitting, define residualized outcomes and exposures:

\[
\widetilde{Y}_i
=
Y_i-\widehat{g}^{(-k)}(X_i^{C}),
\qquad
\widetilde{T}_i
=
T_i-\widehat{m}^{(-k)}(X_i^{C}),
\]
where $(-k)$ indicates nuisance models estimated without fold $k$.

The partially linear DML estimator is

\[
\widehat{\theta}_{DML}
=
\frac{
\sum_{i=1}^{N}
\widetilde{T}_i\widetilde{Y}_i
}{
\sum_{i=1}^{N}
\widetilde{T}_i^2
}.
\]

For binary outcomes, let
\[
\widehat{\mu}_t(X_i^{C})
=
E(Y_i\mid T_i=t,X_i^{C}),
\qquad
\widehat{e}(X_i^{C})
=
P(T_i=1\mid X_i^{C}).
\]

A doubly robust score is

\[
\psi_i
=
\widehat{\mu}_1(X_i^{C})
-
\widehat{\mu}_0(X_i^{C})
+
\frac{T_i\{Y_i-\widehat{\mu}_1(X_i^{C})\}}
{\widehat{e}(X_i^{C})}
-
\frac{(1-T_i)\{Y_i-\widehat{\mu}_0(X_i^{C})\}}
{1-\widehat{e}(X_i^{C})},
\]
giving

\[
\widehat{\theta}_{IRM}
=
\frac{1}{N}\sum_{i=1}^{N}\psi_i.
\]

Multiplicity across prespecified lifestyle--outcome contrasts is controlled
using the Benjamini--Hochberg false discovery rate procedure. Estimates were repeated across five independent cross-fitting splits and aggregated by the median. Propensity scores were truncated to the interval from 0.01 to 0.99.

\paragraph{Step 8: Multiagent analytical agreement.}
Let
\[
A_{jr}\in\{0,1\}
\]
indicate whether predictor $j$ receives support from analytical module $r$.
For the applicable modules,

\[
A_{j}
=
\sum_{r\in\mathcal{R}_{j}}A_{jr},
\]
where $\mathcal{R}_{j}$ contains only modules in which variable $j$ was
formally evaluated. The quantity $A_j$ is therefore interpreted as the
\emph{number of supporting analytical modules}, rather than as a validated
clinical score. DML support is assigned only when the variable was explicitly
included in the prespecified DML analysis.

\paragraph{Step 9: Diagnostic-leakage sensitivity analysis.}
Define the diagnosis-proximal feature set

\[
\mathcal{X}_{DP}
=
\{
\mathrm{MMSE},
\mathrm{FunctionalAssessment},
\mathrm{ADL},
\mathrm{MemoryComplaints},
\mathrm{BehavioralProblems}
\}.
\]

The leakage-resistant predictor space is

\[
\mathcal{X}_{LR}
=
\mathcal{X}_{Full}\setminus\mathcal{X}_{DP}.
\]

Models are refitted using $\mathcal{X}_{LR}$ while preserving the original
data partitions. The contribution of diagnosis-proximal variables is
quantified by

\[
\Delta Q
=
Q_{\mathrm{Full}}-Q_{\mathrm{LR}},
\]
for
\[
Q\in
\{
\mathrm{AUROC},
\mathrm{AUPRC},
\mathrm{Sensitivity},
\mathrm{Specificity},
F_1,
\mathrm{Brier}
\}.
\]

\paragraph{Step 10: Integrated multiagent output.}
For participant $i$, the final analytical output is

\[
\mathcal{O}_i
=
\left\{
\widehat{p}_i^{AD},
\boldsymbol{\phi}_i,
\mathbf{G},
\widehat{\boldsymbol{\theta}}_{DML},
\mathbf{A},
\Delta\mathbf{Q}
\right\},
\]
where $\widehat{p}_i^{AD}$ is the predicted probability of AD,
$\boldsymbol{\phi}_i$ contains patient-specific SHAP contributions,
$\mathbf{G}$ contains global feature importance,
$\widehat{\boldsymbol{\theta}}_{DML}$ contains lifestyle-related
covariate-adjusted effect estimates,
$\mathbf{A}$ summarizes agreement across applicable analytical modules,
and $\Delta\mathbf{Q}$ quantifies sensitivity to diagnosis-proximal
predictors.

\bibliographystyle{abbrv}
\bibliography{references}
\end{document}